\documentclass[11pt]{article}

\usepackage{arxiv}

\usepackage[T1]{fontenc}
\usepackage[utf8]{inputenc}
\usepackage{authblk}
\usepackage{hyperref}
\usepackage{url}
\usepackage{booktabs}
\usepackage{amsfonts}
\usepackage{nicefrac}
\usepackage{microtype}
\usepackage{graphicx}
\usepackage{xcolor}
\usepackage[numbers,sort&compress]{natbib}
\usepackage{tikz}
\usetikzlibrary{arrows.meta,positioning,shapes.multipart}
\usepackage{pgfplots}
\title{A Literature-Derived, Process-Resolved Dataset of Steel Mechanical Properties with per-Value Provenance}

\date{}
\author[*]{Daria Taniushkina}
\author[  \hspace{-0.8ex}]{Alexander Kozhukhov}
\author[  \hspace{-0.8ex}]{Sofya Savelyeva}
\author[  \hspace{-0.8ex}]{Maria Kovalchuk}
\author[  \hspace{-0.8ex}]{Dmitrii Veretennikov}
\author[  \hspace{-0.8ex}]{Konstantin Zazulin}
\author[  \hspace{-0.8ex}]{Mikhail Kuzin}
\author[  \hspace{-0.8ex}]{Roman Sultimov}
\author[  \hspace{-0.8ex}]{Aleksandr Volkov}
\author[  \hspace{-0.8ex}]{Yury Maximov}
\affil[*]{Corresponding author: tanyushkinads@my.msu.ru}

\renewcommand{\shorttitle}{Steel mechanical properties dataset with per-value provenance}

\hypersetup{
pdftitle={A Literature-Derived, Process-Resolved Dataset of Steel Mechanical Properties with per-Value Provenance},
pdfauthor={Daria Taniushkina, Alexander Kozhukhov, Sofya Savelyeva, Maria Kovalchuk, Dmitrii Veretennikov, Konstantin Zazulin, Mikhail Kuzin, Roman Sultimov, Aleksandr Volkov, Yury Maximov},
}

\begin{document}
\maketitle

\begin{abstract}
Data-driven design of steels depends on the link between chemical composition, processing and the resulting mechanical properties, yet openly reusable data resolving this link for individual material states are scarce. We present a dataset of 7{,}341 steel material states compiled from 945 open-access (CC~BY~4.0) articles published in \emph{Metals} between 2015 and 2026. The dataset contains 18{,}663 printed values of nine mechanical properties. Every value is linked to its source DOI, its location in the article and a verbatim text fragment, and is classified by provenance (measured in the source study, cited from prior work, supplier certificate or specification requirement). Each state carries its reported composition, the type of composition information and its heat-treatment history. Values were extracted with a schema-constrained, agent-based pipeline and validated by independent re-checking against the source PDFs (3.7\% error, 95\% CI 3.0--4.5\%, $n=2{,}414$), by a blind re-extraction with a different model (93.8\% of production values reproduced) and by physical-consistency checks.
\end{abstract}

\section*{Background \& Summary}
Open compilations of alloy mechanical properties in \emph{Scientific Data} have so far been assembled by manual literature review for specific alloy families or applications: creep of nuclear structural materials (54 sources, 1,583 specimens)~\cite{lee2026creep}, Charpy toughness of reactor pressure-vessel steels (109 publications, 4,961 records)~\cite{lee2025charpy}, multicomponent Ti alloys (282 alloys)~\cite{salvador2022ti}, copper-based alloys (about 1,830 records)~\cite{gorsse2023cu}. 
Text mining has been used to compile synthesis recipes for inorganic materials~\cite{kononova2019textmined,wang2022solution}. For mechanical properties, Tang et al.~\cite{tang2025lowtemp} combined LLM extraction with manual proofreading to build a dataset of alloys tested at low temperature, and SteelProBench~\cite{xu2026steelprobench} used several LLMs to extract 14,825 steel material states from 18,019 articles, recording yield strength, tensile strength and elongation with a link to each source DOI.

Two limitations of existing resources motivate this dataset. First, handbooks and standards report specification values rather than measurements tied to a documented composition and processing history. Second, literature-derived compilations, including those built with LLMs, trace values to the source article but rarely record whether a value was measured in the study, cited from earlier work, taken from a supplier certificate or prescribed by a specification, or how the composition was determined. Both matter for model training. In addition, the largest LLM-extracted steel dataset to date covers tensile properties only~\cite{xu2026steelprobench}.

\begin{figure}[t]\centering
\resizebox{0.9\linewidth}{!}{\begin{tikzpicture}[
  node distance=7mm and 6mm,
  box/.style={draw, rounded corners=2pt, align=center, font=\footnotesize, minimum width=34mm, minimum height=9mm, fill=#1},
  box/.default=white,
  arr/.style={-{Stealth[length=2mm]}, thick},
  lab/.style={font=\scriptsize\itshape, align=left}]
\node[box=gray!10] (cr) {MDPI articles (Crossref)\\ 111{,}549};
\node[box=gray!10, below=of cr] (pool) {\emph{Metals} journal, \\ ``steel'' in title or abstract\\ 4{,}562};
\node[box=gray!10, below=of pool] (pdf) {Full texts (CC BY 4.0)\\ 1{,}066 + 894};
\node[box=gray!10, below=of pdf] (pre) {Keyword pre-screen\\ 945};
\draw[arr] (cr) -- (pool); 
\draw[arr] (pool) -- (pdf); 
% \draw[arr] (pool) -- node[lab, left, xshift=-3mm]{abstract filter:\\ 790 + remaining\\ pool} (pdf); 
\draw[arr] (pdf) -- (pre);
\node[box=blue!8, right=15mm of cr] (ex) {Schema-constrained extraction\\ (batches of 7 articles)};
\node[box=blue!8, below=of ex] (ver) {Independent re-check vs PDF\\ 2{,}414 values sampled};
\node[box=blue!8, below=of ver] (adj) {Adjudication of flags\\ 87 confirmed / 9 refuted};
\node[box=orange!12, below=of adj] (cor) {Correction table\\ (raw outputs never edited)};
\node[box=green!12, below=of cor] (asm) {Deterministic assembly\\ states $\cdot$ measurements $\cdot$ sources};
\node[box=blue!8, below=of asm] (spec) {Specimen-type labelling\\ (agent, 1{,}246 states)};
\node[box=green!12, below=of spec] (norm) {Normalisation \\ (composition, \texttt{value\_mpa})};
\node[box=orange!12, below=of norm] (rp) {Release patches\\ (9 exclusions)};
\draw[arr] (pre.east) -- ++(6mm,0) |- (ex.west);
\draw[arr] (ex) -- (ver);
\draw[arr] (ver) -- (adj);
\draw[arr] (adj) -- (cor);
\draw[arr] (cor) -- (asm);
\draw[arr] (asm) -- (spec);
\draw[arr] (spec) -- (norm);
\draw[arr] (norm) -- (rp);
\node[box=yellow!15, right=8mm of ver, minimum width=30mm] (val) {Technical validation\\ blind re-extraction\\ physical checks\\ mask-and-recover};
\draw[arr, dashed] (asm.east) -| (val.south);
\draw[arr] (val.west) -- ++(-5mm,0) |- (cor.east);
\draw[arr] (val.west) -- ++(-5mm,0) |- ([yshift=1.5mm]rp.east);
\end{tikzpicture}}
\caption{Corpus construction (left) and extraction--verification pipeline (right). Grey: corpus; blue: agent stages; orange: correction table; green: deterministic assembly; yellow: technical validation.}
\label{fig:pipeline}
\end{figure}
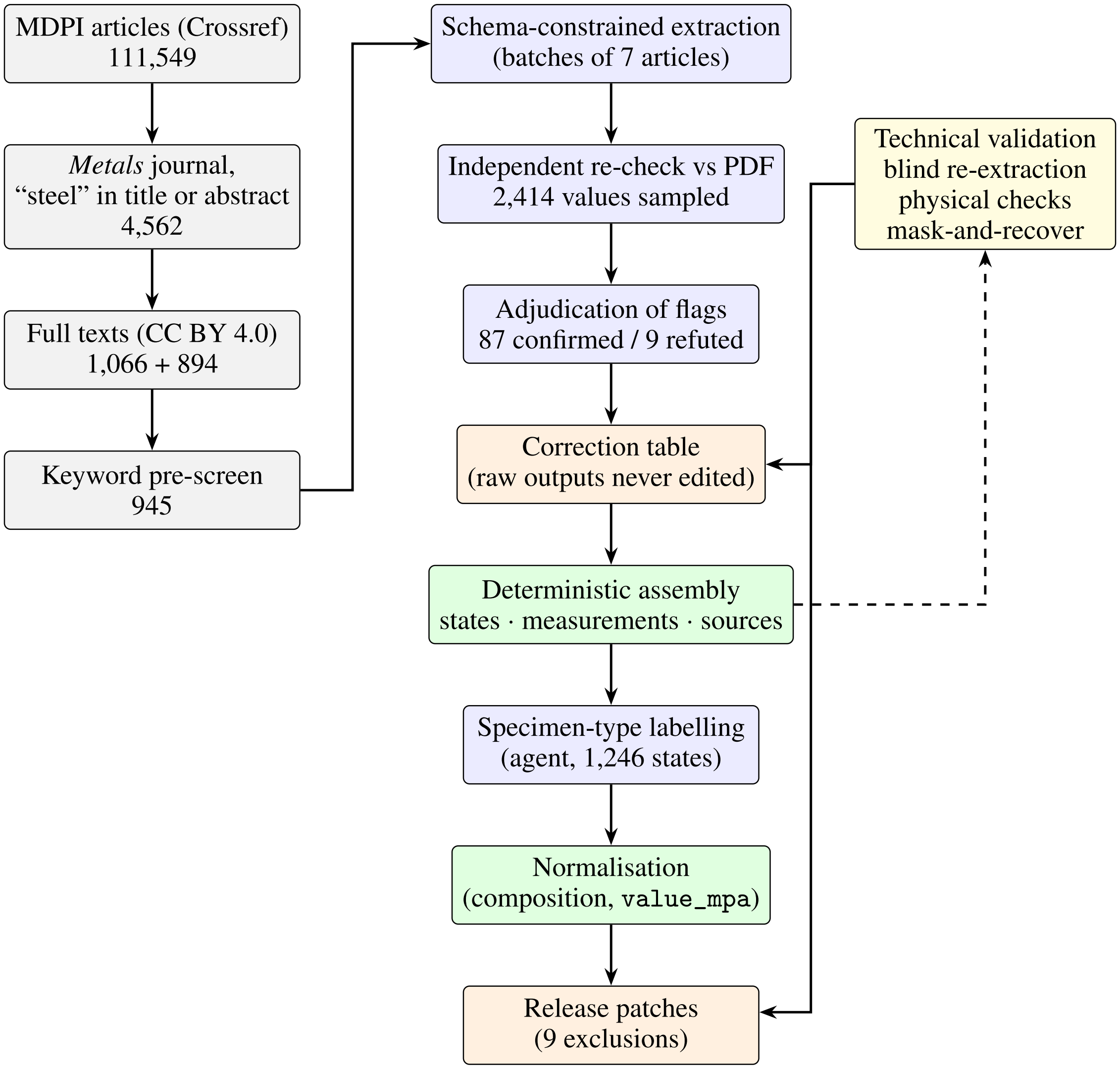

Our dataset is smaller than SteelProBench but differs from it in five respects. It (i) covers nine properties, including hardness, Charpy impact energy, fatigue limit and fracture toughness (Fig.~\ref{fig:props}); (ii) links every value, not only every record, to its location in the article (verbatim text fragment, or a fragment reconstructed from the table row), and labels it with its provenance class (Methods, Extraction schema); (iii) resolves each value to a material state defined by  source article, composition, heat treatment and, where reported, test temperature, and labels each state with its specimen type (Methods, Assembly of material states; Specimen type); (iv) keeps replicates and printed means as separate rows with an aggregate flag (Fig.~\ref{fig:datamodel}); and (v) draws only on CC~BY~4.0 articles, so the compilation itself can be redistributed under CC~BY~4.0 (Fig.~\ref{fig:pipeline}).

\section*{Methods}
\subsection*{Source corpus and licence screening}
We enumerated 111{,}549 MDPI 
% \todo{how about counting only Metals articles here?}
articles from Crossref metadata and selected the 4{,}562 articles published in \emph{Metals} whose title or abstract contains ``steel''. An abstract filter (a steel term, a mechanical-property term and a processing term, with exclusion terms in the title) selected 790 articles as the primary corpus; articles from the remaining pool were added where full texts were obtained.
% \todo{not clear what is this filter for?}. 
Full texts (1{,}066 PDFs) were obtained through the OpenAlex~\cite{priem2022openalex} content API and by manual download from the publisher website (894 PDFs); no automated access to the publisher website was used. OpenAlex metadata are released under a CC0 public-domain licence~\cite{openalex_open}. OpenAlex states that the full texts it provides retain their original copyright and that it grants no additional rights to them~\cite{openalex_fulltext}; use of the articles therefore rests on the CC~BY~4.0 licence of each article, which is recorded in \texttt{sources.csv}.
The PDFs are not redistributed; the dataset contains the extracted values and verbatim fragments, each attributed to its source article by DOI.

\subsection*{Pre-screen}
PDFs were converted to text (\texttt{pdftotext}, layout mode). Articles with fewer than ten mentions of mechanical-property keywords were not sent to extraction (945 of 1{,}066 passed). On 109 labelled pilot articles this threshold retained 36 of 36 articles with usable data; the threshold was chosen on the same articles. All 945 included articles carry a Crossref licence URL of CC~BY~4.0.

\subsection*{Extraction schema}
One row is written per printed value, recording the material designation, composition as printed, composition type and method, processing route, heat treatment and its status, test temperature, test method, orientation, replicate identifier, property, value, unit, statistic, test standard, provenance, value source (table, text, figure data label, table inside a figure), location and a verbatim snippet. Values that can only be read off a plot axis were not extracted. Composition is classified as \emph{measured} only when the article names an analysis method for that material. Fitted or model-derived parameters, compression strengths and coating properties are out of scope.

\subsection*{Extraction and verification}
Articles were processed in batches of seven by large-language-model agents (Claude-5.5-Opus~\cite{anthropic2026opus55}) that read the text and, where tables were garbled, the PDF pages. Each batch was checked by an independent agent that re-verified up to three values per article against the PDF and listed values missed entirely. Flags were adjudicated by a third agent against the PDF (96 flags; 87 confirmed, 9 refuted). Confirmed corrections were written to a correction table and applied by a deterministic script; raw extraction outputs were never edited. The correction table (380 rules) combines adjudicated checker flags (including verified sibling records and 10 article-wide rules), wave-1 corrections, physical-check annotations and two build fixes; rules can only set a field or exclude a row.

\subsection*{Assembly of material states}
A deterministic script groups rows into material states keyed by source, material designation, heat treatment and test temperature, and fails on conflicting composition information within a state. States are assigned to tiers: \emph{strict} (a value measured in the source study, composition analysed with a named method or certified, and an explicit or described heat treatment; 1{,}502 states),
\emph{core} (meets strict except for composition type; excludes strict; 3{,}540) and \emph{other} (no
measured value, or no composition, or no heat-treatment information; 2{,}299). Composition strings are normalised to per-element columns (95.8\% of non-empty strings parsed), keeping bounds (``$<$'', ``max'') and ranges and converting ppm.

\subsection*{Specimen type}
Each core and strict state was assigned a specimen type: base material, joint (cross-joint specimens whose property is a joint property), weld metal, heat-affected zone (real or simulated), clad or deposited layer, or additively manufactured part. Keyword rules over the material description were applied first; on a validation sample they were reliable for base material (234 of 234 keyword-base states confirmed against the PDFs, Wilson lower bound 98.4\%) but not for the other classes (60.7\% overall accuracy on random articles). All states not classified as base by the rules (1{,}246 states, including the validation sample) were therefore labelled from the PDF with a cited evidence phrase. The resulting distribution is: base 4{,}274, heat-affected zone 279, additively manufactured 202, joint 145, weld metal 108, clad or deposit 34.

\section*{Data Records}
\begin{figure}[t]\centering
\resizebox{\linewidth}{!}{\begin{tikzpicture}[
  tbl/.style={draw, rectangle split, rectangle split parts=2, align=left, font=\scriptsize, rounded corners=1pt, inner sep=3pt, text width=44mm},
  rel/.style={-{Stealth[length=2mm]}, thick}]
\node[tbl, rectangle split part fill={green!15,white}] (src) {\textbf{sources.csv} (945)
  \nodepart{two} \texttt{source\_id} (PK, OpenAlex)\\ \texttt{doi}, \texttt{title}, \texttt{year}\\ \texttt{license} (CC BY 4.0)\\ \texttt{pdf\_sha256}};
\node[tbl, rectangle split part fill={blue!12,white}, right=10mm of src] (st) {\textbf{states.csv} (7{,}341)
  \nodepart{two} \texttt{state\_id} (PK), \texttt{source\_id} (FK)\\ \texttt{material\_designation}, \texttt{steel\_class}\\ \texttt{composition\_wt\_pct}, \texttt{composition\_type}\\ \texttt{heat\_treatment}, \texttt{ht\_status}\\ \texttt{test\_temperature\_C}, \texttt{specimen\_type}\\ \texttt{tier} (strict / core / other)};
\node[tbl, rectangle split part fill={orange!15,white}, right=10mm of st] (ms) {\textbf{measurements.csv} (18{,}663)
  \nodepart{two} \texttt{measurement\_id} (PK), \texttt{state\_id} (FK)\\ \texttt{property}, \texttt{value}, \texttt{unit}\\ \texttt{value\_stat}, \texttt{is\_aggregate}\\ \texttt{value\_nature}, \texttt{value\_source}\\ \texttt{source\_location}, \texttt{verbatim\_snippet}};
\node[tbl, rectangle split part fill={gray!12,white}, below=6mm of st] (cn) {\textbf{composition\_norm.csv}
  \nodepart{two} \texttt{state\_id} (FK); one column per element (wt.\%); bounds and ranges kept};
\draw[rel] (src) -- node[above, font=\scriptsize]{1:n} (st);
\draw[rel] (st) -- node[above, font=\scriptsize]{1:n} (ms);
\draw[rel] (st) -- node[right, font=\scriptsize]{1:1} (cn);
\end{tikzpicture}}
\caption{Data structure. Numbers in brackets are row counts. PK, primary key (unique row identifier); FK, foreign key (refers to the primary key of the linked table). Arrows show the links between tables: 1:n, one row links to many rows; 1:1, one row to one row.}
\label{fig:datamodel}
\end{figure}
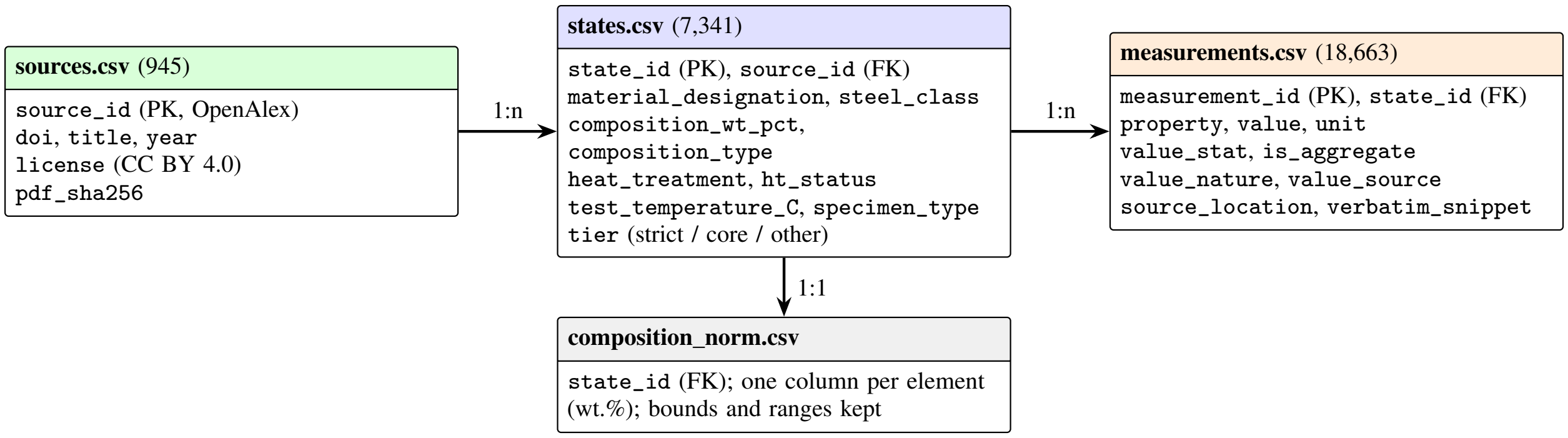

% The dataset is deposited in Zenodo (\url{https://doi.org/10.5281/zenodo.24231683})~\cite{steelpp2026data} under a CC~BY~4.0 licence. 
The data are distributed as linked CSV tables (Fig.~\ref{fig:datamodel}); every column is defined in the data dictionary in \texttt{README.md} of the data archive. Values are stored as printed; for yield strength, tensile strength and fatigue limit a derived column \texttt{value\_mpa}
% \todo{not mentioned in fig. 2}
gives the value in MPa (7{,}733 values, of which 124 were rescaled from GPa, ksi or N\,m$^{-2}$; 2 normalised fatigue ratios are not convertible). 9 extracted values that are internally impossible in the source article (a yield-strength column with an unidentifiable unit that exceeds the tensile strength) are not in \texttt{measurements.csv} but are provided with the reason in \texttt{measurements\_excluded.csv}.

\section*{Data Overview}
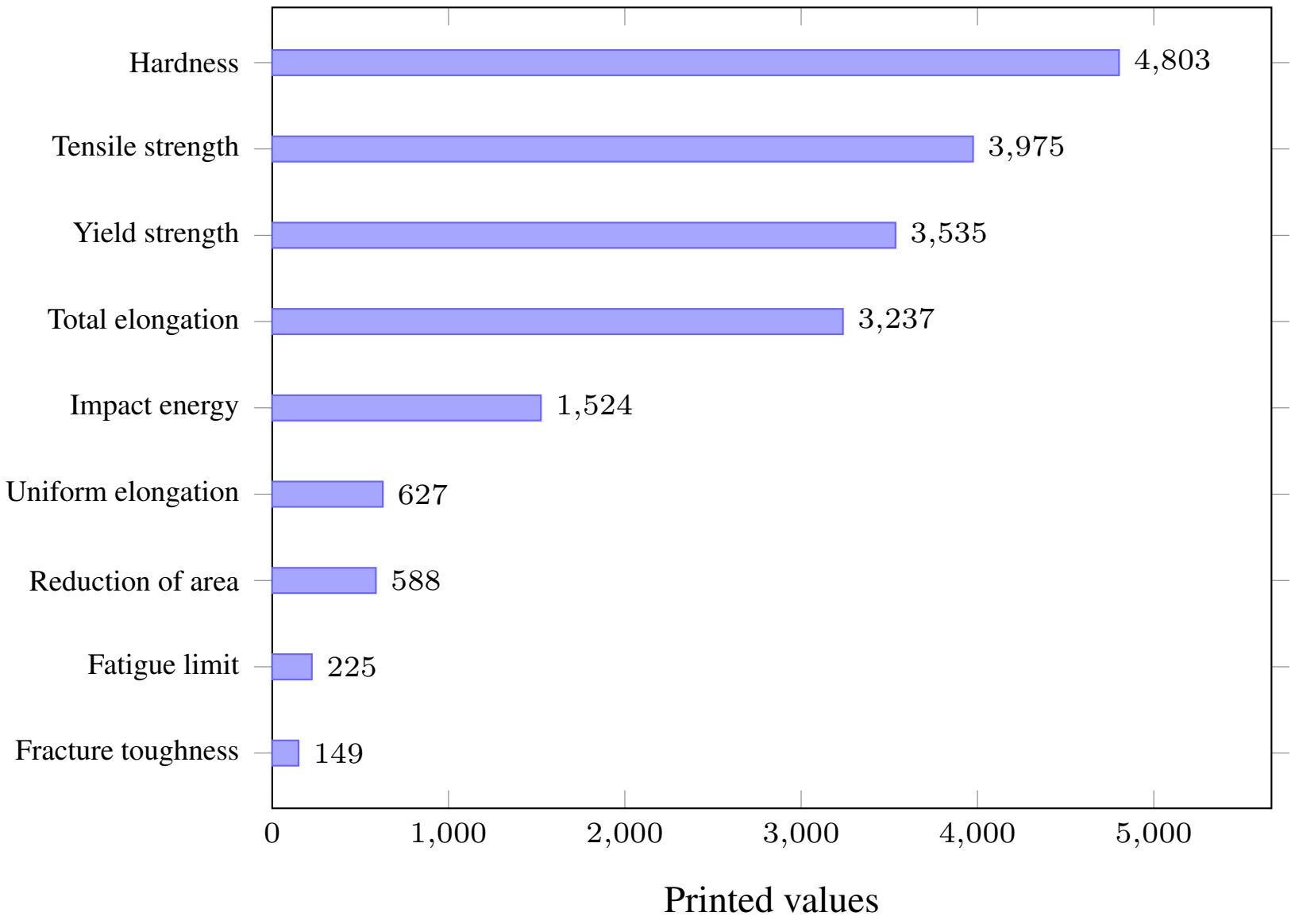
\begin{figure}[t]\centering
\begin{tikzpicture}
\begin{axis}[xbar, width=0.6\linewidth, height=0.5\linewidth, xmin=0, xlabel={Printed values}, symbolic y coords={Fracture toughness,Fatigue limit,Reduction of area,Uniform elongation,Impact energy,Total elongation,Yield strength,Tensile strength,Hardness},
  ytick=data, nodes near coords, nodes near coords style={font=\scriptsize}, tick label style={font=\scriptsize}, label style={font=\small}, bar width=6pt, enlarge y limits=0.08, enlarge x limits={upper, value=0.18}]
\addplot[fill=blue!35, draw=blue!60] table[col sep=comma, x=n, y=label] {prop_counts.csv};
\end{axis}
\end{tikzpicture}
\caption{Printed values per property.}
\label{fig:props}
\end{figure}

Property coverage is shown in Fig.~\ref{fig:props}. Provenance of the 18{,}663 values: measured in the source study 14{,}901, cited prior work 2{,}431, specification requirement 482, supplier/certificate 96, unclear 753. Value source: table 13{,}421, text 3{,}936, figure data label 1{,}101, table within a figure 205. Composition type among core and strict states: unclear 2{,}675, measured 1{,}303, specification range 446, nominal 413, certificate 199.

% \begin{figure}[t]\centering
% \begin{tikzpicture}
% \begin{axis}[xbar, width=0.6\linewidth, height=0.5\linewidth, xmin=0, xlabel={Printed values}, symbolic y coords={Fracture toughness,Fatigue limit,Reduction of area,Uniform elongation,Impact energy,Total elongation,Yield strength,Tensile strength,Hardness},
%   ytick=data, nodes near coords, nodes near coords style={font=\scriptsize}, tick label style={font=\scriptsize}, label style={font=\small}, bar width=6pt, enlarge y limits=0.08, enlarge x limits={upper, value=0.18}]
% \addplot[fill=blue!35, draw=blue!60] table[col sep=comma, x=n, y=label] {\tabpropcounts};
% \end{axis}
% \end{tikzpicture}
% \caption{Printed values per property.}
% \label{fig:props}
% \end{figure}

\section*{Technical Validation}
\paragraph{Independent re-checking.} Checker agents re-verified 2{,}414 sampled values against the PDFs; 89 were wrong (3.7\%, Wilson 95\% CI 3.0--4.5\%). Error rates did not differ significantly between extraction waves within the filtered corpus and were higher for articles outside the filter (welded joints, coatings, additive manufacturing). Checkers also reported 149 values missed by extraction.

\paragraph{Blind re-extraction with a different model.} 30 randomly selected articles were re-extracted by a different model (Claude-5.5-Sonnet \cite{anthropic2026sonnet55}) without access to the production outputs.For values classified as measured in the source study (all nine properties), 93.8\% of production values were reproduced and 94.4\% of audit values were present in production (Jaccard 0.889); 19 of 30 articles agreed exactly. Most disagreements concern the provenance class rather than the number.

\paragraph{Expert ground truth.} An author trained in metallurgy annotated 20 randomly selected articles (random seed 11; disjoint from the blind re-extraction sample) from the PDFs into a structured workbook, without access to the production values. Optical character recognition was used only to read table contents; all values and classifications were entered by the annotator. Values were matched on property and numeric value. Of 330 production values, 317 were in the annotation (precision 96.1\%, 95\% CI 93.4--97.7\%); of 334 annotated values, 317 were in production (recall 94.9\%, 92.0--96.8\%). All unmatched values were checked against the PDFs: 7 were the same printed value repeated in several table rows (recorded once by the annotator, per row by the pipeline), 4 were correct cited values not annotated, 2 were scope disagreements (counted as production errors), and 17 were values missed by production, 6 of them in a single article that yielded no values. With duplicates removed and correct unannotated values counted, precision was 99.4\% (97.8--99.8\%) and recall 95.0\% (92.1--96.8\%). On matched values, agreement was 98.7\% for provenance class, 100.0\% for value source and 99.4\% for specimen type, but only 70.7\% for composition type: 84 of the 93 disagreements are compositions printed without an analysis method, which the annotator classed as nominal and the pipeline as unclear. The pipeline rule was not changed after this comparison; users should read \texttt{unclear} as ``provenance not stated''.

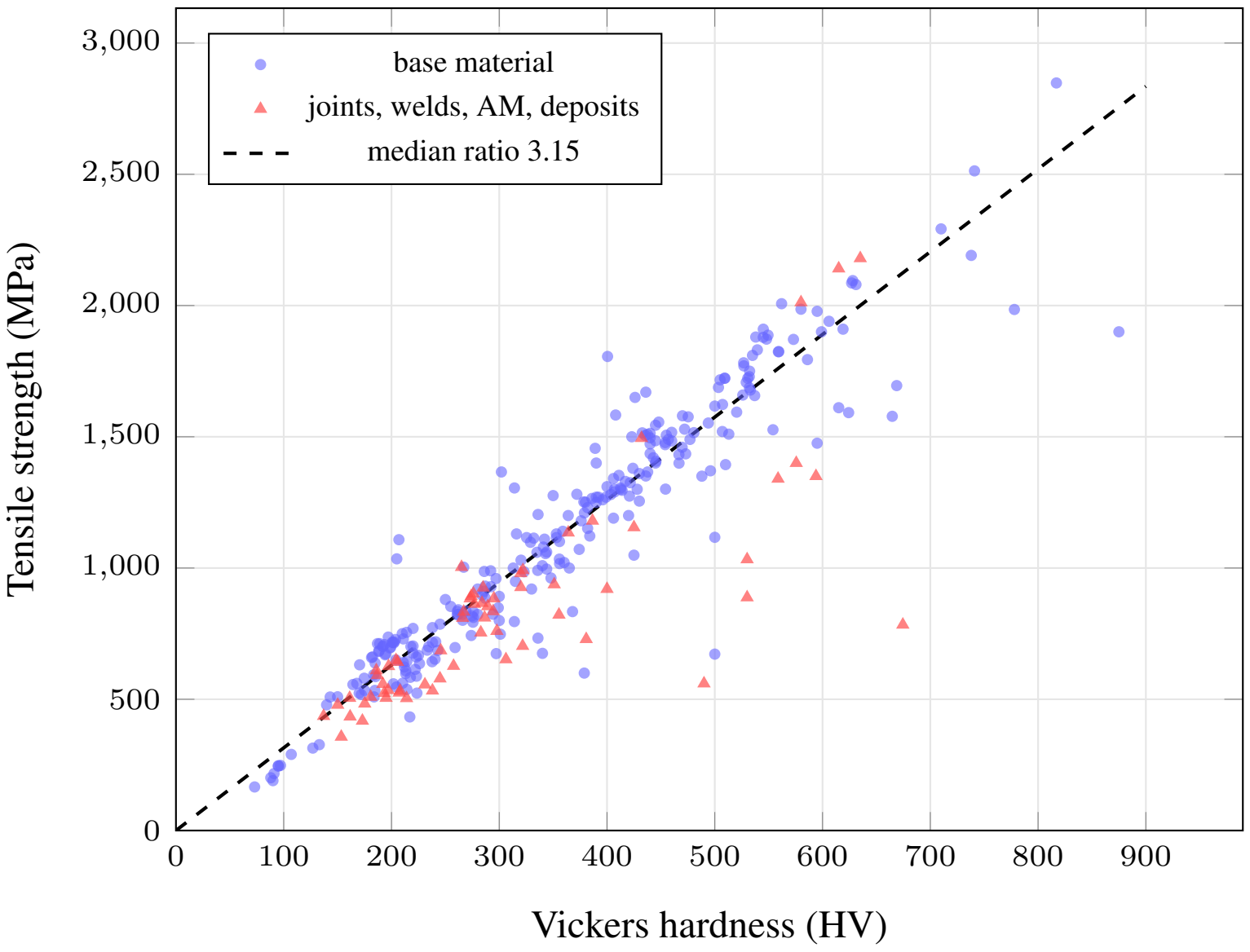
\begin{figure}[t]\centering
\begin{tikzpicture}
\begin{axis}[width=0.62\linewidth, height=0.5\linewidth, xlabel={Vickers hardness (HV)}, ylabel={Tensile strength (MPa)},
  xmin=0, ymin=0, grid=major, grid style={gray!20}, legend pos=north west, legend style={font=\scriptsize}, tick label style={font=\scriptsize}, label style={font=\small}]
\addplot[only marks, mark=*, mark size=1.1pt, blue!60, opacity=0.6] table[col sep=comma, x=HV, y=UTS, restrict expr to domain={\thisrow{base}}{1:1}] {hv_uts.csv};
\addlegendentry{base material}
\addplot[only marks, mark=triangle*, mark size=1.4pt, red!70, opacity=0.7] table[col sep=comma, x=HV, y=UTS, restrict expr to domain={\thisrow{base}}{0:0}] {hv_uts.csv};
\addlegendentry{joints, welds, AM, deposits}
\addplot[black, thick, dashed, domain=0:900, samples=2] {3.15*x};
\addlegendentry{median ratio 3.15}
\end{axis}
\end{tikzpicture}
\caption{Tensile strength versus Vickers hardness for states reporting both (measured values, core and strict tiers).}
\label{fig:utshv}
\end{figure}

\paragraph{Physical consistency.} Pairing yield and tensile strength printed in the same table row, yield strength exceeded tensile strength in 12 of 1{,}593 pairs in core and strict states (5 states; all tiers: 13 of 2{,}384 pairs, 6 states). All were checked against the PDFs: 3 states come from one article with swapped column headers (annotated, not altered); the others are genuine (a dynamic test at $10^3$~s$^{-1}$ with adiabatic softening, a packaging steel without work hardening, and one cited value). The ratio of tensile strength to Vickers hardness had a median of 3.15 (5th--95th percentile 2.27--3.65, $n=340$; Fig.~\ref{fig:utshv}). 
% All 36 states flagged by bound or ratio checks were adjudicated against the PDFs: 31 reflected genuine physics (joint strength versus local microhardness, phase microhardness, hot tensile tests), 5 were inconsistencies in the source articles (annotated, not altered) and 0 were extraction errors.
Bound checks (yield strength 20--3{,}500~MPa, tensile strength 50--4{,}000~MPa, elongation 0--120\%, reduction of area 0--100\%, impact energy 0--500~J), a tensile-strength-to-hardness ratio window of 2.2--4.5 and a state-level check for tensile strength below yield strength flagged 36 states. These checks apply to values reported in MPa, \%, J or HV, which is 10{,}885 of the 12{,}931 measured values in core and strict states. They can detect only gross unit, scale or property-assignment errors, not values assigned to the wrong material state, wrong provenance classes or wrong composition types, the dominant error classes in the re-checking. LLM agents adjudicated all 36 flagged states against the PDFs: 31 reflected genuine physics (joint strength versus local microhardness, phase microhardness, hot tensile tests), 5 were inconsistencies in the source articles (annotated, not altered) and none were extraction errors.

% \begin{figure}[t]\centering
% \begin{tikzpicture}
% \begin{axis}[width=0.62\linewidth, height=0.5\linewidth, xlabel={Vickers hardness (HV)}, ylabel={Tensile strength (MPa)},
%   xmin=0, ymin=0, grid=major, grid style={gray!20}, legend pos=north west, legend style={font=\scriptsize}, tick label style={font=\scriptsize}, label style={font=\small}]
% \addplot[only marks, mark=*, mark size=1.1pt, blue!60, opacity=0.6] table[col sep=comma, x=HV, y=UTS, restrict expr to domain={\thisrow{base}}{1:1}] {\tabutshv};
% \addlegendentry{base material}
% \addplot[only marks, mark=triangle*, mark size=1.4pt, red!70, opacity=0.7] table[col sep=comma, x=HV, y=UTS, restrict expr to domain={\thisrow{base}}{0:0}] {\tabutshv};
% \addlegendentry{joints, welds, AM, deposits}
% \addplot[black, thick, dashed, domain=0:900, samples=2] {3.15*x};
% \addlegendentry{median ratio 3.15}
% \end{axis}
% \end{tikzpicture}
% \caption{Tensile strength versus Vickers hardness for states reporting both (measured values, core and strict tiers).}
% \label{fig:utshv}
% \end{figure}

\paragraph{Predictive consistency (mask-and-recover).} Each state's tensile strength was predicted from composition, yield strength, hardness, elongation and test temperature with TabPFN~v3 \cite{hollmann2025tabpfn} under five-fold cross-validation grouped by article (1{,}944 states, 432 articles): $R^2=0.769$, MAE $=138.5$~MPa (Histogram Gradient Boosting Trees \cite{Ke2017lightGBM}: $R^2=0.701$, MAE $=171.0$~MPa). Composition and test temperature alone gave $R^2=0.481$. Of the 69 states with residuals above 553.9~MPa, 25 were non-base specimens (15 joints) and 44 base material; the largest residuals were joint strengths of welded or bonded specimens, which motivated the specimen-type annotation. No predicted values are included in the dataset. TabPFN~v3 was used for this non-commercial validation analysis under the TABPFN-3 Non-Commercial License v1.0 (Prior Labs GmbH); the gradient-boosting baseline uses only open-source software.

\section*{Usage Notes}
\begin{itemize}
\item Use \texttt{tier}, \texttt{composition\_type} and \texttt{specimen\_type} to choose the strictness of a training set.
\item Use \texttt{is\_aggregate} and \texttt{replicate\_group} to avoid double counting replicates and printed means.
\item Evaluate predictive models with splits grouped by \texttt{source\_id}; random splits leak article-specific conditions.
\item Joint, weld-metal and heat-affected-zone values describe local or joint properties, not the base steel; filter on \texttt{specimen\_type} = base for composition--processing--property models.
\item Hardness values carry their scale in \texttt{unit}; no hardness conversions were applied. Use \texttt{value\_mpa} for strengths; values below 50~MPa are genuine hot-tensile results (750--1360~$^\circ$C) or porous materials and should be filtered by \texttt{test\_temperature\_C}.
\item \texttt{composition\_type} = \texttt{unclear} means that the article does not state where the composition comes from; in the expert ground-truth sample such compositions were usually judged nominal.
\item Specification requirements and cited values are retained but flagged; exclude them for measured-property studies.
\item Scope and limitations; all sources are open-access articles from a single journal (\emph{Metals}, 2015--2026), so the composed dataset reflects that journal's publications and is not representative of steels in general or of the wider literature. Values were extracted by language-model agents and carry residual errors. Values that can be read only from plot axes were not extracted, so the absence of a value from the dataset does not mean the article does not report it. The data are literature values that carry the uncertainties of the source studies; they are not certified data and must not be used as design allowables. Before using any value that is critical for an application, check it against the source.
\end{itemize}

\section*{Data Availability}
The dataset is available from Zenodo~\cite{steelpp2026data} under a CC~BY~4.0 licence. The record contains three archives: \texttt{steel\_pp\_v1\_data.zip} (\texttt{sources.csv}, \texttt{states.csv},  \texttt{composition\_\allowbreak norm.csv}, \texttt{measurements.csv}, \texttt{measurements\_excluded.csv}, \texttt{README.md} with the data dictionary, the licence, a build summary and SHA-256 checksums), \texttt{steel\_pp\_v1\_validation.zip} (inputs and results of all validation steps described in Technical Validation, including the expert annotation workbook) and \texttt{steel\_pp\_v1\_code.zip} (see Code Availability).

\section*{Code Availability}
The code is deposited with the data in Zenodo (\texttt{steel\_pp\_v1\_code.zip}, ~\cite{steelpp2026data}. Deterministic scripts for correction application, state assembly, composition normalisation, physical checks, audit comparison and rendering of all numbers in this manuscript are provided; table and input hashes are recorded in a freeze file.

\bibliographystyle{unsrtnat}
\bibliography{references}

\section*{Author Contributions}
DT: Conceptualization, Methodology, Software, Writing -- original draft. AK: Data curation, Software. SS: Validation, Investigation. MK: Data curation, Validation. DV: Software, Formal analysis. KZ: Investigation, Visualization. MK: Validation, Writing -- review \& editing. RS: Resources, Project administration. AV: Methodology, Writing -- review \& editing. YM: Supervision, Writing -- review \& editing. All authors have approved the final manuscript.

\section*{Competing Interests}
The authors have no competing interests to declare that are
relevant to the content of this article.

\section*{Funding}
Not applicable.

\end{document}